\documentclass[10pt]{article}
\usepackage[a4paper,margin=0.9in]{geometry}
\usepackage[T1]{fontenc}
\usepackage{lmodern}
\usepackage{microtype}
\usepackage{amsmath,amssymb}
\usepackage{graphicx}
\usepackage{booktabs}
\usepackage{array}
\usepackage[numbers,sort&compress]{natbib}
\usepackage{enumitem}
\usepackage{caption}
\usepackage{url}
\usepackage[hidelinks]{hyperref}
\setlist{nosep,leftmargin=1.5em}
\expandafter\def\csname ceilQoneUP12\endcsname{+0.039 [+0.018, +0.064]}
\expandafter\def\csname ceilQoneUP12m\endcsname{+0.039}
\expandafter\def\csname ceilnUP12\endcsname{62}
\expandafter\def\csname ceilQzeroUP12\endcsname{$-$0.002 [$-$0.005, +0.004]}
\expandafter\def\csname ceilQzeroUP12m\endcsname{$-$0.002}
\expandafter\def\csname ceilnUP12\endcsname{62}
\expandafter\def\csname ceilgainUP12\endcsname{+0.042 [+0.025, +0.053]}
\expandafter\def\csname ceilgainUP12m\endcsname{+0.042}
\expandafter\def\csname ceilnUP12\endcsname{62}
\expandafter\def\csname ceilQoneregUP12\endcsname{+0.160 [+0.081, +0.254]}
\expandafter\def\csname ceilQoneregUP12m\endcsname{+0.160}
\expandafter\def\csname ceilnregUP12\endcsname{62}
\expandafter\def\csname ceilQzeroregUP12\endcsname{+0.019 [+0.004, +0.033]}
\expandafter\def\csname ceilQzeroregUP12m\endcsname{+0.019}
\expandafter\def\csname ceilnregUP12\endcsname{62}
\expandafter\def\csname ceilgainregUP12\endcsname{+0.128 [+0.071, +0.201]}
\expandafter\def\csname ceilgainregUP12m\endcsname{+0.128}
\expandafter\def\csname ceilnregUP12\endcsname{62}
\expandafter\def\csname ceilQoneUP24\endcsname{+0.046 [+0.035, +0.065]}
\expandafter\def\csname ceilQoneUP24m\endcsname{+0.046}
\expandafter\def\csname ceilnUP24\endcsname{62}
\expandafter\def\csname ceilQzeroUP24\endcsname{$-$0.003 [$-$0.006, +0.001]}
\expandafter\def\csname ceilQzeroUP24m\endcsname{$-$0.003}
\expandafter\def\csname ceilnUP24\endcsname{62}
\expandafter\def\csname ceilgainUP24\endcsname{+0.055 [+0.033, +0.068]}
\expandafter\def\csname ceilgainUP24m\endcsname{+0.055}
\expandafter\def\csname ceilnUP24\endcsname{62}
\expandafter\def\csname ceilQoneregUP24\endcsname{+0.156 [+0.097, +0.336]}
\expandafter\def\csname ceilQoneregUP24m\endcsname{+0.156}
\expandafter\def\csname ceilnregUP24\endcsname{62}
\expandafter\def\csname ceilQzeroregUP24\endcsname{+0.009 [+0.004, +0.017]}
\expandafter\def\csname ceilQzeroregUP24m\endcsname{+0.009}
\expandafter\def\csname ceilnregUP24\endcsname{62}
\expandafter\def\csname ceilgainregUP24\endcsname{+0.147 [+0.097, +0.286]}
\expandafter\def\csname ceilgainregUP24m\endcsname{+0.147}
\expandafter\def\csname ceilnregUP24\endcsname{62}
\expandafter\def\csname ceilQoneSL12\endcsname{+0.062 [+0.011, +0.141]}
\expandafter\def\csname ceilQoneSL12m\endcsname{+0.062}
\expandafter\def\csname ceilnSL12\endcsname{17}
\expandafter\def\csname ceilQzeroSL12\endcsname{$-$0.007 [$-$0.023, +0.007]}
\expandafter\def\csname ceilQzeroSL12m\endcsname{$-$0.007}
\expandafter\def\csname ceilnSL12\endcsname{17}
\expandafter\def\csname ceilgainSL12\endcsname{+0.075 [+0.001, +0.126]}
\expandafter\def\csname ceilgainSL12m\endcsname{+0.075}
\expandafter\def\csname ceilnSL12\endcsname{17}
\expandafter\def\csname ceilQoneregSL12\endcsname{+0.051 [$-$0.011, +0.072]}
\expandafter\def\csname ceilQoneregSL12m\endcsname{+0.051}
\expandafter\def\csname ceilnregSL12\endcsname{17}
\expandafter\def\csname ceilQzeroregSL12\endcsname{$-$0.009 [$-$0.043, +0.011]}
\expandafter\def\csname ceilQzeroregSL12m\endcsname{$-$0.009}
\expandafter\def\csname ceilnregSL12\endcsname{17}
\expandafter\def\csname ceilgainregSL12\endcsname{+0.041 [+0.018, +0.083]}
\expandafter\def\csname ceilgainregSL12m\endcsname{+0.041}
\expandafter\def\csname ceilnregSL12\endcsname{17}
\expandafter\def\csname ceilQoneSL24\endcsname{+0.072 [+0.005, +0.131]}
\expandafter\def\csname ceilQoneSL24m\endcsname{+0.072}
\expandafter\def\csname ceilnSL24\endcsname{17}
\expandafter\def\csname ceilQzeroSL24\endcsname{+0.000 [$-$0.017, +0.010]}
\expandafter\def\csname ceilQzeroSL24m\endcsname{+0.000}
\expandafter\def\csname ceilnSL24\endcsname{17}
\expandafter\def\csname ceilgainSL24\endcsname{+0.073 [+0.023, +0.130]}
\expandafter\def\csname ceilgainSL24m\endcsname{+0.073}
\expandafter\def\csname ceilnSL24\endcsname{17}
\expandafter\def\csname ceilQoneregSL24\endcsname{+0.057 [+0.021, +0.125]}
\expandafter\def\csname ceilQoneregSL24m\endcsname{+0.057}
\expandafter\def\csname ceilnregSL24\endcsname{17}
\expandafter\def\csname ceilQzeroregSL24\endcsname{$-$0.008 [$-$0.011, +0.051]}
\expandafter\def\csname ceilQzeroregSL24m\endcsname{$-$0.008}
\expandafter\def\csname ceilnregSL24\endcsname{17}
\expandafter\def\csname ceilgainregSL24\endcsname{+0.049 [+0.027, +0.118]}
\expandafter\def\csname ceilgainregSL24m\endcsname{+0.049}
\expandafter\def\csname ceilnregSL24\endcsname{17}
\expandafter\def\csname ceilQoneAC12\endcsname{+0.018 [+0.009, +0.024]}
\expandafter\def\csname ceilQoneAC12m\endcsname{+0.018}
\expandafter\def\csname ceilnAC12\endcsname{149}
\expandafter\def\csname ceilQzeroAC12\endcsname{+0.000 [+0.000, +0.001]}
\expandafter\def\csname ceilQzeroAC12m\endcsname{+0.000}
\expandafter\def\csname ceilnAC12\endcsname{149}
\expandafter\def\csname ceilgainAC12\endcsname{+0.015 [+0.009, +0.023]}
\expandafter\def\csname ceilgainAC12m\endcsname{+0.015}
\expandafter\def\csname ceilnAC12\endcsname{149}
\expandafter\def\csname ceilQoneregAC12\endcsname{+0.032 [+0.021, +0.042]}
\expandafter\def\csname ceilQoneregAC12m\endcsname{+0.032}
\expandafter\def\csname ceilnregAC12\endcsname{144}
\expandafter\def\csname ceilQzeroregAC12\endcsname{+0.000 [+0.000, +0.002]}
\expandafter\def\csname ceilQzeroregAC12m\endcsname{+0.000}
\expandafter\def\csname ceilnregAC12\endcsname{144}
\expandafter\def\csname ceilgainregAC12\endcsname{+0.030 [+0.021, +0.042]}
\expandafter\def\csname ceilgainregAC12m\endcsname{+0.030}
\expandafter\def\csname ceilnregAC12\endcsname{144}
\expandafter\def\csname ceilQoneAC24\endcsname{+0.024 [+0.018, +0.034]}
\expandafter\def\csname ceilQoneAC24m\endcsname{+0.024}
\expandafter\def\csname ceilnAC24\endcsname{149}
\expandafter\def\csname ceilQzeroAC24\endcsname{+0.001 [$-$0.001, +0.003]}
\expandafter\def\csname ceilQzeroAC24m\endcsname{+0.001}
\expandafter\def\csname ceilnAC24\endcsname{149}
\expandafter\def\csname ceilgainAC24\endcsname{+0.023 [+0.014, +0.031]}
\expandafter\def\csname ceilgainAC24m\endcsname{+0.023}
\expandafter\def\csname ceilnAC24\endcsname{149}
\expandafter\def\csname ceilQoneregAC24\endcsname{+0.059 [+0.041, +0.076]}
\expandafter\def\csname ceilQoneregAC24m\endcsname{+0.059}
\expandafter\def\csname ceilnregAC24\endcsname{143}
\expandafter\def\csname ceilQzeroregAC24\endcsname{+0.004 [+0.002, +0.007]}
\expandafter\def\csname ceilQzeroregAC24m\endcsname{+0.004}
\expandafter\def\csname ceilnregAC24\endcsname{143}
\expandafter\def\csname ceilgainregAC24\endcsname{+0.048 [+0.035, +0.068]}
\expandafter\def\csname ceilgainregAC24m\endcsname{+0.048}
\expandafter\def\csname ceilnregAC24\endcsname{143}
\expandafter\def\csname epsUP\endcsname{+0.025 [+0.011, +0.034]}
\expandafter\def\csname epsregUP\endcsname{+0.057 [+0.044, +0.076]}
\expandafter\def\csname epsSL\endcsname{+0.025 [+0.005, +0.051]}
\expandafter\def\csname epsregSL\endcsname{+0.044 [$-$0.014, +0.127]}
\expandafter\def\csname epsAC\endcsname{+0.048 [+0.039, +0.059]}
\expandafter\def\csname epsregAC\endcsname{+0.058 [+0.048, +0.074]}
\expandafter\def\csname resqninetyUP12\endcsname{+0.059 [+0.042, +0.078]}
\expandafter\def\csname resnUP12\endcsname{53}
\expandafter\def\csname resqseventyfiveUP12\endcsname{+0.028 [+0.013, +0.060]}
\expandafter\def\csname resnUP12\endcsname{53}
\expandafter\def\csname resqninetyUP24\endcsname{+0.072 [+0.044, +0.090]}
\expandafter\def\csname resnUP24\endcsname{53}
\expandafter\def\csname resqseventyfiveUP24\endcsname{+0.054 [+0.017, +0.084]}
\expandafter\def\csname resnUP24\endcsname{53}
\expandafter\def\csname resqninetySL12\endcsname{+0.273 [$-$0.064, +0.414]}
\expandafter\def\csname resnSL12\endcsname{12}
\expandafter\def\csname resqseventyfiveSL12\endcsname{+0.110 [+0.005, +0.173]}
\expandafter\def\csname resnSL12\endcsname{12}
\expandafter\def\csname resqninetySL24\endcsname{+0.380 [$-$0.161, +0.480]}
\expandafter\def\csname resnSL24\endcsname{12}
\expandafter\def\csname resqseventyfiveSL24\endcsname{+0.205 [$-$0.104, +0.300]}
\expandafter\def\csname resnSL24\endcsname{12}
\expandafter\def\csname resqninetyAC12\endcsname{+0.032 [+0.016, +0.052]}
\expandafter\def\csname resnAC12\endcsname{149}
\expandafter\def\csname resqseventyfiveAC12\endcsname{+0.000 [+0.000, +0.000]}
\expandafter\def\csname resnAC12\endcsname{149}
\expandafter\def\csname resqninetyAC24\endcsname{+0.055 [+0.033, +0.083]}
\expandafter\def\csname resnAC24\endcsname{149}
\expandafter\def\csname resqseventyfiveAC24\endcsname{+0.009 [+0.004, +0.018]}
\expandafter\def\csname resnAC24\endcsname{149}
\expandafter\def\csname edtnUP12\endcsname{+0.003 [+0.001, +0.005]}
\expandafter\def\csname edtnctrlUP12\endcsname{+0.000 [+0.000, +0.000]}
\expandafter\def\csname eftGUP12\endcsname{$-$0.001 [$-$0.001, +0.001]}
\expandafter\def\csname eftDUP12\endcsname{$-$0.001 [$-$0.001, +0.001]}
\expandafter\def\csname eftRUP12\endcsname{$-$0.001 [$-$0.001, +0.001]}
\expandafter\def\csname eftQUP12\endcsname{+0.002 [$-$0.001, +0.006]}
\expandafter\def\csname edtnUP24\endcsname{+0.004 [$-$0.001, +0.007]}
\expandafter\def\csname edtnctrlUP24\endcsname{+0.000 [+0.000, +0.001]}
\expandafter\def\csname eftGUP24\endcsname{$-$0.002 [$-$0.004, +0.000]}
\expandafter\def\csname eftDUP24\endcsname{$-$0.002 [$-$0.005, $-$0.001]}
\expandafter\def\csname eftRUP24\endcsname{$-$0.002 [$-$0.005, +0.000]}
\expandafter\def\csname eftQUP24\endcsname{+0.000 [$-$0.001, +0.001]}
\expandafter\def\csname eelevenUP\endcsname{+0.0031 [+0.0001, +0.0049]}
\expandafter\def\csname edtnSL12\endcsname{+0.003 [$-$0.006, +0.003]}
\expandafter\def\csname edtnctrlSL12\endcsname{+0.000 [$-$0.001, +0.002]}
\expandafter\def\csname eftGSL12\endcsname{$-$0.001 [$-$0.003, +0.001]}
\expandafter\def\csname eftDSL12\endcsname{$-$0.001 [$-$0.003, +0.000]}
\expandafter\def\csname eftRSL12\endcsname{$-$0.002 [$-$0.003, +0.000]}
\expandafter\def\csname eftQSL12\endcsname{+0.012 [+0.000, +0.023]}
\expandafter\def\csname edtnSL24\endcsname{$-$0.001 [$-$0.004, +0.002]}
\expandafter\def\csname edtnctrlSL24\endcsname{+0.000 [$-$0.004, +0.002]}
\expandafter\def\csname eftGSL24\endcsname{$-$0.002 [$-$0.005, +0.002]}
\expandafter\def\csname eftDSL24\endcsname{$-$0.001 [$-$0.006, +0.001]}
\expandafter\def\csname eftRSL24\endcsname{$-$0.001 [$-$0.005, +0.002]}
\expandafter\def\csname eftQSL24\endcsname{$-$0.001 [$-$0.004, +0.004]}
\expandafter\def\csname eelevenSL\endcsname{+0.0060 [$-$0.0003, +0.0181]}
\expandafter\def\csname edtnAC12\endcsname{+0.001 [+0.000, +0.002]}
\expandafter\def\csname edtnctrlAC12\endcsname{+0.000 [+0.000, +0.000]}
\expandafter\def\csname eftGAC12\endcsname{+0.000 [+0.000, +0.000]}
\expandafter\def\csname eftDAC12\endcsname{+0.000 [+0.000, +0.000]}
\expandafter\def\csname eftRAC12\endcsname{+0.000 [+0.000, +0.000]}
\expandafter\def\csname eftQAC12\endcsname{+0.000 [$-$0.001, +0.001]}
\expandafter\def\csname edtnAC24\endcsname{+0.006 [+0.004, +0.007]}
\expandafter\def\csname edtnctrlAC24\endcsname{+0.000 [+0.000, +0.000]}
\expandafter\def\csname eftGAC24\endcsname{+0.000 [+0.000, +0.001]}
\expandafter\def\csname eftDAC24\endcsname{+0.000 [+0.000, +0.001]}
\expandafter\def\csname eftRAC24\endcsname{+0.000 [+0.000, +0.001]}
\expandafter\def\csname eftQAC24\endcsname{+0.001 [+0.000, +0.002]}
\expandafter\def\csname eelevenAC\endcsname{$-$0.0008 [$-$0.0013, $-$0.0005]}
\expandafter\def\csname coldprodUP12\endcsname{+0.313 [+0.214, +0.373]}
\expandafter\def\csname coldprodUP12m\endcsname{+0.313}
\expandafter\def\csname coldprodUP12lo\endcsname{+0.214}
\expandafter\def\csname coldnUP12\endcsname{52}
\expandafter\def\csname coldnbrUP12\endcsname{+0.008 [+0.002, +0.022]}
\expandafter\def\csname coldnbrUP12m\endcsname{+0.008}
\expandafter\def\csname coldnbrUP12lo\endcsname{+0.002}
\expandafter\def\csname coldnUP12\endcsname{52}
\expandafter\def\csname coldgapfullUP12\endcsname{$-$0.038 [$-$0.090, $-$0.019]}
\expandafter\def\csname coldgapfullUP12m\endcsname{$-$0.038}
\expandafter\def\csname coldgapfullUP12lo\endcsname{$-$0.090}
\expandafter\def\csname coldnUP12\endcsname{52}
\expandafter\def\csname coldfzeroUP12\endcsname{$-$0.762 [$-$1.298, $-$0.460]}
\expandafter\def\csname coldfzeroUP12m\endcsname{$-$0.762}
\expandafter\def\csname coldfzeroUP12lo\endcsname{$-$1.298}
\expandafter\def\csname coldnUP12\endcsname{52}
\expandafter\def\csname coldfoneUP12\endcsname{+0.154 [$-$0.064, +0.440]}
\expandafter\def\csname coldfoneUP12m\endcsname{+0.154}
\expandafter\def\csname coldfoneUP12lo\endcsname{$-$0.064}
\expandafter\def\csname coldnUP12\endcsname{52}
\expandafter\def\csname coldlateUP12\endcsname{$-$0.010 [$-$0.052, +0.006]}
\expandafter\def\csname coldprodUP24\endcsname{+0.352 [+0.290, +0.462]}
\expandafter\def\csname coldprodUP24m\endcsname{+0.352}
\expandafter\def\csname coldprodUP24lo\endcsname{+0.290}
\expandafter\def\csname coldnUP24\endcsname{52}
\expandafter\def\csname coldnbrUP24\endcsname{+0.028 [+0.005, +0.052]}
\expandafter\def\csname coldnbrUP24m\endcsname{+0.028}
\expandafter\def\csname coldnbrUP24lo\endcsname{+0.005}
\expandafter\def\csname coldnUP24\endcsname{52}
\expandafter\def\csname coldgapfullUP24\endcsname{$-$0.049 [$-$0.102, $-$0.014]}
\expandafter\def\csname coldgapfullUP24m\endcsname{$-$0.049}
\expandafter\def\csname coldgapfullUP24lo\endcsname{$-$0.102}
\expandafter\def\csname coldnUP24\endcsname{52}
\expandafter\def\csname coldfzeroUP24\endcsname{$-$0.921 [$-$1.841, $-$0.659]}
\expandafter\def\csname coldfzeroUP24m\endcsname{$-$0.921}
\expandafter\def\csname coldfzeroUP24lo\endcsname{$-$1.841}
\expandafter\def\csname coldnUP24\endcsname{52}
\expandafter\def\csname coldfoneUP24\endcsname{+0.331 [+0.059, +0.728]}
\expandafter\def\csname coldfoneUP24m\endcsname{+0.331}
\expandafter\def\csname coldfoneUP24lo\endcsname{+0.059}
\expandafter\def\csname coldnUP24\endcsname{52}
\expandafter\def\csname coldlateUP24\endcsname{$-$0.032 [$-$0.057, $-$0.012]}
\expandafter\def\csname coldprodSL12\endcsname{+0.097 [$-$0.048, +0.226]}
\expandafter\def\csname coldprodSL12m\endcsname{+0.097}
\expandafter\def\csname coldprodSL12lo\endcsname{$-$0.048}
\expandafter\def\csname coldnSL12\endcsname{14}
\expandafter\def\csname coldnbrSL12\endcsname{+0.044 [+0.008, +0.124]}
\expandafter\def\csname coldnbrSL12m\endcsname{+0.044}
\expandafter\def\csname coldnbrSL12lo\endcsname{+0.008}
\expandafter\def\csname coldnSL12\endcsname{14}
\expandafter\def\csname coldgapfullSL12\endcsname{$-$0.038 [$-$0.083, +0.023]}
\expandafter\def\csname coldgapfullSL12m\endcsname{$-$0.038}
\expandafter\def\csname coldgapfullSL12lo\endcsname{$-$0.083}
\expandafter\def\csname coldnSL12\endcsname{14}
\expandafter\def\csname coldfzeroSL12\endcsname{$-$0.136 [$-$0.360, +0.214]}
\expandafter\def\csname coldfzeroSL12m\endcsname{$-$0.136}
\expandafter\def\csname coldfzeroSL12lo\endcsname{$-$0.360}
\expandafter\def\csname coldnSL12\endcsname{14}
\expandafter\def\csname coldfoneSL12\endcsname{+0.025 [$-$0.084, +0.355]}
\expandafter\def\csname coldfoneSL12m\endcsname{+0.025}
\expandafter\def\csname coldfoneSL12lo\endcsname{$-$0.084}
\expandafter\def\csname coldnSL12\endcsname{14}
\expandafter\def\csname coldlateSL12\endcsname{+0.064 [$-$0.090, +0.181]}
\expandafter\def\csname coldprodSL24\endcsname{+0.132 [$-$0.127, +0.382]}
\expandafter\def\csname coldprodSL24m\endcsname{+0.132}
\expandafter\def\csname coldprodSL24lo\endcsname{$-$0.127}
\expandafter\def\csname coldnSL24\endcsname{14}
\expandafter\def\csname coldnbrSL24\endcsname{+0.092 [$-$0.001, +0.193]}
\expandafter\def\csname coldnbrSL24m\endcsname{+0.092}
\expandafter\def\csname coldnbrSL24lo\endcsname{$-$0.001}
\expandafter\def\csname coldnSL24\endcsname{14}
\expandafter\def\csname coldgapfullSL24\endcsname{$-$0.015 [$-$0.091, +0.056]}
\expandafter\def\csname coldgapfullSL24m\endcsname{$-$0.015}
\expandafter\def\csname coldgapfullSL24lo\endcsname{$-$0.091}
\expandafter\def\csname coldnSL24\endcsname{14}
\expandafter\def\csname coldfzeroSL24\endcsname{$-$0.109 [$-$0.501, +0.272]}
\expandafter\def\csname coldfzeroSL24m\endcsname{$-$0.109}
\expandafter\def\csname coldfzeroSL24lo\endcsname{$-$0.501}
\expandafter\def\csname coldnSL24\endcsname{14}
\expandafter\def\csname coldfoneSL24\endcsname{+0.064 [$-$0.060, +0.431]}
\expandafter\def\csname coldfoneSL24m\endcsname{+0.064}
\expandafter\def\csname coldfoneSL24lo\endcsname{$-$0.060}
\expandafter\def\csname coldnSL24\endcsname{14}
\expandafter\def\csname coldlateSL24\endcsname{+0.062 [$-$0.123, +0.178]}
\expandafter\def\csname curveOWNa\endcsname{$-$4.27 [$-$6.82, $-$2.71]}
\expandafter\def\csname curveOWNam\endcsname{$-$4.27}
\expandafter\def\csname curveCOLDa\endcsname{$-$1.45 [$-$3.13, $-$0.65]}
\expandafter\def\csname curveCOLDam\endcsname{$-$1.45}
\expandafter\def\csname curveF1a\endcsname{$-$0.56 [$-$3.67, $-$0.03]}
\expandafter\def\csname curveF1am\endcsname{$-$0.56}
\expandafter\def\csname curveFULLa\endcsname{+0.19 [+0.09, +0.37]}
\expandafter\def\csname curveFULLam\endcsname{+0.19}
\expandafter\def\csname curveOWNb\endcsname{$-$3.96 [$-$4.63, $-$1.53]}
\expandafter\def\csname curveOWNbm\endcsname{$-$3.96}
\expandafter\def\csname curveCOLDb\endcsname{$-$0.19 [$-$0.37, $-$0.05]}
\expandafter\def\csname curveCOLDbm\endcsname{$-$0.19}
\expandafter\def\csname curveF1b\endcsname{$-$0.55 [$-$2.55, $-$0.21]}
\expandafter\def\csname curveF1bm\endcsname{$-$0.55}
\expandafter\def\csname curveFULLb\endcsname{+0.04 [$-$0.03, +0.17]}
\expandafter\def\csname curveFULLbm\endcsname{+0.04}
\expandafter\def\csname curveOWNc\endcsname{$-$0.07 [$-$0.22, +0.04]}
\expandafter\def\csname curveOWNcm\endcsname{$-$0.07}
\expandafter\def\csname curveCOLDc\endcsname{+0.01 [$-$0.11, +0.15]}
\expandafter\def\csname curveCOLDcm\endcsname{+0.01}
\expandafter\def\csname curveF1c\endcsname{$-$0.35 [$-$1.01, $-$0.12]}
\expandafter\def\csname curveF1cm\endcsname{$-$0.35}
\expandafter\def\csname curveFULLc\endcsname{+0.05 [$-$0.03, +0.21]}
\expandafter\def\csname curveFULLcm\endcsname{+0.05}
\expandafter\def\csname curveOWNd\endcsname{+0.00 [$-$0.10, +0.03]}
\expandafter\def\csname curveOWNdm\endcsname{+0.00}
\expandafter\def\csname curveCOLDd\endcsname{$-$0.04 [$-$0.12, +0.00]}
\expandafter\def\csname curveCOLDdm\endcsname{$-$0.04}
\expandafter\def\csname curveF1d\endcsname{$-$0.38 [$-$0.81, $-$0.14]}
\expandafter\def\csname curveF1dm\endcsname{$-$0.38}
\expandafter\def\csname curveFULLd\endcsname{+0.01 [$-$0.01, +0.07]}
\expandafter\def\csname curveFULLdm\endcsname{+0.01}
\expandafter\def\csname synprodarch112lo\endcsname{+0.005}
\expandafter\def\csname synprodarch112hi\endcsname{+0.051}
\expandafter\def\csname synprodarch112mean\endcsname{+0.028}
\expandafter\def\csname synnarch1\endcsname{2}
\expandafter\def\csname synprodarch112pos\endcsname{1/2}
\expandafter\def\csname synnbrarch112lo\endcsname{$-$0.001}
\expandafter\def\csname synnbrarch112hi\endcsname{+0.001}
\expandafter\def\csname synnbrarch112mean\endcsname{+0.000}
\expandafter\def\csname synnarch1\endcsname{2}
\expandafter\def\csname synnbrarch112pos\endcsname{0/2}
\expandafter\def\csname synprodarch124lo\endcsname{+0.117}
\expandafter\def\csname synprodarch124hi\endcsname{+0.163}
\expandafter\def\csname synprodarch124mean\endcsname{+0.140}
\expandafter\def\csname synnarch1\endcsname{2}
\expandafter\def\csname synprodarch124pos\endcsname{2/2}
\expandafter\def\csname synnbrarch124lo\endcsname{$-$0.001}
\expandafter\def\csname synnbrarch124hi\endcsname{+0.005}
\expandafter\def\csname synnbrarch124mean\endcsname{+0.002}
\expandafter\def\csname synnarch1\endcsname{2}
\expandafter\def\csname synnbrarch124pos\endcsname{0/2}
\expandafter\def\csname synprodcov112lo\endcsname{+0.006}
\expandafter\def\csname synprodcov112hi\endcsname{+0.055}
\expandafter\def\csname synprodcov112mean\endcsname{+0.035}
\expandafter\def\csname synncov1\endcsname{3}
\expandafter\def\csname synprodcov112pos\endcsname{1/3}
\expandafter\def\csname synnbrcov112lo\endcsname{$-$0.001}
\expandafter\def\csname synnbrcov112hi\endcsname{+0.003}
\expandafter\def\csname synnbrcov112mean\endcsname{+0.001}
\expandafter\def\csname synncov1\endcsname{3}
\expandafter\def\csname synnbrcov112pos\endcsname{1/3}
\expandafter\def\csname synprodcov124lo\endcsname{+0.065}
\expandafter\def\csname synprodcov124hi\endcsname{+0.148}
\expandafter\def\csname synprodcov124mean\endcsname{+0.116}
\expandafter\def\csname synncov1\endcsname{3}
\expandafter\def\csname synprodcov124pos\endcsname{2/3}
\expandafter\def\csname synnbrcov124lo\endcsname{+0.002}
\expandafter\def\csname synnbrcov124hi\endcsname{+0.009}
\expandafter\def\csname synnbrcov124mean\endcsname{+0.006}
\expandafter\def\csname synncov1\endcsname{3}
\expandafter\def\csname synnbrcov124pos\endcsname{2/3}
\expandafter\def\csname synprodnull12lo\endcsname{+0.004}
\expandafter\def\csname synprodnull12hi\endcsname{+0.065}
\expandafter\def\csname synprodnull12mean\endcsname{+0.036}
\expandafter\def\csname synnnull\endcsname{6}
\expandafter\def\csname synprodnull12pos\endcsname{2/6}
\expandafter\def\csname synnbrnull12lo\endcsname{+0.000}
\expandafter\def\csname synnbrnull12hi\endcsname{+0.001}
\expandafter\def\csname synnbrnull12mean\endcsname{+0.000}
\expandafter\def\csname synnnull\endcsname{6}
\expandafter\def\csname synnbrnull12pos\endcsname{0/6}
\expandafter\def\csname synprodnull24lo\endcsname{+0.070}
\expandafter\def\csname synprodnull24hi\endcsname{+0.179}
\expandafter\def\csname synprodnull24mean\endcsname{+0.121}
\expandafter\def\csname synnnull\endcsname{6}
\expandafter\def\csname synprodnull24pos\endcsname{6/6}
\expandafter\def\csname synnbrnull24lo\endcsname{+0.002}
\expandafter\def\csname synnbrnull24hi\endcsname{+0.008}
\expandafter\def\csname synnbrnull24mean\endcsname{+0.004}
\expandafter\def\csname synnnull\endcsname{6}
\expandafter\def\csname synnbrnull24pos\endcsname{3/6}
\expandafter\def\csname det0p012gain\endcsname{+0.0000}
\expandafter\def\csname det0p012rate\endcsname{0/4}
\expandafter\def\csname det0p012rateb\endcsname{0/4}
\expandafter\def\csname det0p024gain\endcsname{$-$0.0001}
\expandafter\def\csname det0p024rate\endcsname{0/4}
\expandafter\def\csname det0p024rateb\endcsname{0/4}
\expandafter\def\csname det0p0512gain\endcsname{$-$0.0001}
\expandafter\def\csname det0p0512rate\endcsname{0/4}
\expandafter\def\csname det0p0512rateb\endcsname{0/4}
\expandafter\def\csname det0p0524gain\endcsname{+0.0000}
\expandafter\def\csname det0p0524rate\endcsname{1/4}
\expandafter\def\csname det0p0524rateb\endcsname{0/4}
\expandafter\def\csname det0p112gain\endcsname{+0.0003}
\expandafter\def\csname det0p112rate\endcsname{1/4}
\expandafter\def\csname det0p112rateb\endcsname{0/4}
\expandafter\def\csname det0p124gain\endcsname{+0.0004}
\expandafter\def\csname det0p124rate\endcsname{1/4}
\expandafter\def\csname det0p124rateb\endcsname{0/4}
\expandafter\def\csname det0p212gain\endcsname{+0.0057}
\expandafter\def\csname det0p212rate\endcsname{3/4}
\expandafter\def\csname det0p212rateb\endcsname{1/4}
\expandafter\def\csname det0p224gain\endcsname{+0.0069}
\expandafter\def\csname det0p224rate\endcsname{3/4}
\expandafter\def\csname det0p224rateb\endcsname{1/4}
\expandafter\def\csname det0p412gain\endcsname{+0.0226}
\expandafter\def\csname det0p412rate\endcsname{3/4}
\expandafter\def\csname det0p412rateb\endcsname{4/4}
\expandafter\def\csname det0p424gain\endcsname{+0.0261}
\expandafter\def\csname det0p424rate\endcsname{2/4}
\expandafter\def\csname det0p424rateb\endcsname{4/4}
\expandafter\def\csname det1p012gain\endcsname{+0.0502}
\expandafter\def\csname det1p012rate\endcsname{3/4}
\expandafter\def\csname det1p012rateb\endcsname{4/4}
\expandafter\def\csname det1p024gain\endcsname{+0.0546}
\expandafter\def\csname det1p024rate\endcsname{3/4}
\expandafter\def\csname det1p024rateb\endcsname{4/4}
\expandafter\def\csname dptsUP\endcsname{179}
\expandafter\def\csname ddaysUP\endcsname{1\,863}
\expandafter\def\csname dobsUP\endcsname{0.23}
\expandafter\def\csname dnineUP\endcsname{158}
\expandafter\def\csname dscoredUP\endcsname{124}
\expandafter\def\csname dirrUP\endcsname{62}
\expandafter\def\csname dregUP\endcsname{62}
\expandafter\def\csname dscoredthUP\endcsname{115}
\expandafter\def\csname dptsSL\endcsname{117}
\expandafter\def\csname ddaysSL\endcsname{366}
\expandafter\def\csname dobsSL\endcsname{0.61}
\expandafter\def\csname dnineSL\endcsname{112}
\expandafter\def\csname dscoredSL\endcsname{34}
\expandafter\def\csname dirrSL\endcsname{17}
\expandafter\def\csname dregSL\endcsname{17}
\expandafter\def\csname dscoredthSL\endcsname{32}
\expandafter\def\csname dptsAC\endcsname{1\,655}
\expandafter\def\csname ddaysAC\endcsname{2\,192}
\expandafter\def\csname dobsAC\endcsname{0.39}
\expandafter\def\csname dnineAC\endcsname{1\,605}
\expandafter\def\csname dscoredAC\endcsname{292}
\expandafter\def\csname dirrAC\endcsname{149}
\expandafter\def\csname dregAC\endcsname{143}
\expandafter\def\csname ctlGDplanted12\endcsname{+0.032 [+0.026, +0.039]}
\expandafter\def\csname ctlGDplanted12m\endcsname{+0.032}
\expandafter\def\csname ctlGplanted12\endcsname{+0.051 [+0.043, +0.056]}
\expandafter\def\csname ctlGplanted12m\endcsname{+0.051}
\expandafter\def\csname ctlDplanted12\endcsname{+0.014 [+0.010, +0.022]}
\expandafter\def\csname ctlDplanted12m\endcsname{+0.014}
\expandafter\def\csname ctlRplanted12\endcsname{+0.010 [+0.007, +0.015]}
\expandafter\def\csname ctlRplanted12m\endcsname{+0.010}
\expandafter\def\csname ctlGDplanted24\endcsname{+0.031 [+0.028, +0.039]}
\expandafter\def\csname ctlGDplanted24m\endcsname{+0.031}
\expandafter\def\csname ctlGplanted24\endcsname{+0.050 [+0.044, +0.053]}
\expandafter\def\csname ctlGplanted24m\endcsname{+0.050}
\expandafter\def\csname ctlDplanted24\endcsname{+0.012 [+0.009, +0.018]}
\expandafter\def\csname ctlDplanted24m\endcsname{+0.012}
\expandafter\def\csname ctlRplanted24\endcsname{+0.014 [+0.009, +0.017]}
\expandafter\def\csname ctlRplanted24m\endcsname{+0.014}
\expandafter\def\csname ctlGDnull12\endcsname{$-$0.000 [$-$0.001, +0.001]}
\expandafter\def\csname ctlGDnull12m\endcsname{$-$0.000}
\expandafter\def\csname ctlGnull12\endcsname{+0.002 [$-$0.000, +0.002]}
\expandafter\def\csname ctlGnull12m\endcsname{+0.002}
\expandafter\def\csname ctlDnull12\endcsname{+0.001 [+0.000, +0.002]}
\expandafter\def\csname ctlDnull12m\endcsname{+0.001}
\expandafter\def\csname ctlRnull12\endcsname{+0.000 [$-$0.000, +0.002]}
\expandafter\def\csname ctlRnull12m\endcsname{+0.000}
\expandafter\def\csname ctlGDnull24\endcsname{+0.000 [$-$0.000, +0.000]}
\expandafter\def\csname ctlGDnull24m\endcsname{+0.000}
\expandafter\def\csname ctlGnull24\endcsname{+0.001 [$-$0.000, +0.002]}
\expandafter\def\csname ctlGnull24m\endcsname{+0.001}
\expandafter\def\csname ctlDnull24\endcsname{+0.001 [$-$0.000, +0.002]}
\expandafter\def\csname ctlDnull24m\endcsname{+0.001}
\expandafter\def\csname ctlRnull24\endcsname{+0.000 [$-$0.000, +0.002]}
\expandafter\def\csname ctlRnull24m\endcsname{+0.000}

\newcommand{\n}[1]{\text{\csname #1\endcsname}}
\newcommand{\pin}{L_\tau}
\title{\textbf{Quantile Models of Outage Share at Grid-Monitored Sites: Predictability Ceiling and Matched-Control Cold-Start Evaluation}}
\author{Zablon Ombiro\\\small Strathmore University, Nairobi, Kenya\\\small \texttt{zablon.ombiro@strathmore.edu}}
\date{}
\begin{document}
\maketitle
\begin{center}
\fbox{\parbox{0.94\textwidth}{\small This work has been submitted to the IEEE for possible publication. Copyright may be transferred without notice, after which this version may no longer be accessible.}}
\end{center}
\begin{abstract}
\noindent Sites behind unreliable power grids need to know how much of the next 12 to 24 hours the grid will be down. We study how well this can be predicted from a site's own power record, and how a model for a new site with almost no history should be tested. We use half-hourly records from 179 sites in Uttar Pradesh, 117 in Sierra Leone and a sample from Greater Accra, and score gradient boosting quantile models against each site's time-of-week quantiles. At irregular sites the calendar alone gives no gain, while seven recent-outage features add a gain of 0.055 at 24 hours in Uttar Pradesh. For new sites, the usual comparison with a naive own-history table shows a gain of 0.121 even on synthetic fleets where neighbours carry no information, and a shuffled-neighbour control shows the true neighbour effect is near zero. That gain therefore says nothing about neighbours. On real fleets our controls are too weak to credit neighbours, and all three cold-start decision rules we set before the real runs were missed. We report these misses and give a short checklist for claims about new sites.
\end{abstract}
\noindent\textbf{Keywords:} outage prediction, quantile models, cold start, matched control, grid monitoring

\section{Introduction}
Clinics, telecom towers, mini-grids and homes with batteries must decide when to charge, when to start a generator and how much reserve to keep. Each decision needs a statement about the near future of the grid \emph{at that site}. Outage prediction papers target utility regions and use weather and asset data~\cite{wang2024,das2025,rastgoo2025}, or generate outage scenarios~\cite{zhu2026,zhang2026}. Open African outage data are mostly system-level load-shedding counts~\cite{tshuma2026}; site-level monitor data~\cite{nline2024} are rarer. We study the site-level problem and ask three questions that a practitioner needs answered first.
\begin{enumerate}
\item \textbf{Ceiling.} How much can a model gain over a per-site time-of-week average, and how far are simple predictors from an entropy limit (Sec.~\ref{sec:ceiling})?
\item \textbf{Neighbours.} Do other sites in the fleet tell us anything about a site that already has history (Sec.~\ref{sec:fleet})?
\item \textbf{New sites.} How should a model for a site with days of history be tested, so that a gain is credited to neighbours only when a matched control agrees (Sec.~\ref{sec:cold})?
\end{enumerate}
Our contributions are: (i) a leave-sites-out cold-start protocol with decision rules written down before the real runs and a matched shuffled-neighbour control; (ii) a demonstration, on synthetic fleets with planted effects, that the usual comparison with a naive own-history table overstates what neighbours add; (iii) interval-reported results on three real fleets, including the rules we missed; (iv) a synthetic generator and test harness, released with the code.

\textbf{Related work.} We use the pinball loss~\cite{koenker1978} as a proper score for quantile forecasts~\cite{gneiting2007}; the choice of score can change model rankings~\cite{landsgesell2026,serafin2024}. Predictability limits follow Song et al.~\cite{song2010} with the estimator of Kontoyiannis et al.~\cite{kontoyiannis1998}. Cold start is a known evaluation problem in recommender systems, where Schein et al.~\cite{schein2002} argue for heuristic baselines; our matched control plays that role. We hold out blocks of data rather than random rows~\cite{roberts2017} and bootstrap over sites~\cite{field2007}. Models are gradient-boosted trees~\cite{ke2017}; simple baselines can be competitive for load forecasts~\cite{moosbrugger2025}. Pretrained time-series models and their benchmarks~\cite{ansari2025,aksu2024,shchur2025} are now used for cold start~\cite{longarini2026}. Benchmark leakage is a known risk~\cite{meyer2025}, and accuracy and decision value can differ~\cite{lipiecki2026}. We do not compare with pretrained models here.
\section{Problem, data and scores}\label{sec:data}
\paragraph{Availability series.} For site $s$ and half-hour bin $t$, $a(s,t)\in\{0,1,\varnothing\}$ means grid down, up or missing. For Uttar Pradesh (ESMI minute-wise voltage~\cite{esmi2019}) a minute is powered at 130\,V or more; a bin is down when fewer than five of its minutes are powered and missing when too few minutes were recorded. For the nLine devices (Accra, Sierra Leone) a bin is down when at least half its readings carry the unpowered flag and missing when fewer than eight readings exist. Missing bins are never filled in. A site is scored only with at least 120 observed days, 30 outage events before and 10 after the cut-off.
\paragraph{Target.} For a horizon of $H$ bins ($H{=}24$ is 12\,h, $H{=}48$ is 24\,h) and an origin $t$ at which the site is up and at least 80\% of the next $H$ bins are observed, the target is the share of the horizon spent down:
\begin{equation}
y(s,t,H)=\frac{1}{H}\sum_{k=1}^{H}\mathbf 1\{a(s,t+k)=0\}\in[0,1].
\end{equation}
The test period is the last six months of the series used for each site, never used in training. (This is a development window; a later final window in the project log was not touched.)
\paragraph{Score.} For $\tau\in\{.1,.25,.5,.75,.9\}$ a model gives a quantile $q_\tau$ and is scored by the pinball loss
\begin{equation}
\pin(y,q)=\max\{\tau(y-q),(\tau-1)(y-q)\}.
\end{equation}
With $\bar L_m(s)$ the mean loss of model $m$ at site $s$, the \emph{skill} against the climatology model $C$ (per-site quantiles by time-of-week slot) and the gain of one model over another are
\begin{align}
\mathrm{sk}_m(s)&=1-\bar L_m(s)/\bar L_C(s),\\
\Delta_{m,m'}(s)&=\mathrm{sk}_m(s)-\mathrm{sk}_{m'}(s).
\end{align}
We report medians over sites, with a site-level percentile bootstrap (2000 resamples, fixed seeds). We use medians because skill is unbounded where a site's climatology is almost constant.
\paragraph{Regularity and models.} A site's regularity index is the lag-one-day autocorrelation of its down indicator in training; sites are split at the median into \emph{regular} and \emph{irregular}. Irregular sites are where outages do not already follow a clock. All models are LightGBM quantile regressions. Models for established sites are pooled over sites (200 trees, 31 leaves, learning rate 0.05, subsample 0.8, column fraction 0.9, at least 200 rows per leaf); cold-start models are smaller (120 trees, 8 leaves, rate 0.06, 150 rows per leaf). $Q_0$ uses calendar features and the site's mean down rate. $Q_1$ adds seven recency features: down share over the last 12\,h, 1 d, 3 d and 14 d, the state of the last bin, hours since the last down bin, and the number of outage onsets in the last 14 d. Features use only bins before the origin.
\begin{table}[htbp]\centering\footnotesize\setlength{\tabcolsep}{4pt}\caption{Fleets and scored sites. Obs.\ is the fraction of site-bins with a recorded value; $\geq$90 d is sites observed for at least 90 days; scored is sites in the recency test (Sec.~\ref{sec:ceiling}); cold is sites in the cold-start test (all strata; its contrasts use the irregular half).}\label{tab:data}
\begin{tabular}{lrrrrrr}\toprule
Fleet & points & days & obs. & $\geq$90 d & scored & cold\\\midrule
Uttar Pradesh & \n{dptsUP} & \n{ddaysUP} & \n{dobsUP} & \n{dnineUP} & \n{dscoredUP} & \n{dscoredthUP}\\
Sierra Leone & \n{dptsSL} & \n{ddaysSL} & \n{dobsSL} & \n{dnineSL} & \n{dscoredSL} & \n{dscoredthSL}\\
Accra (sample) & \n{dptsAC} & \n{ddaysAC} & \n{dobsAC} & \n{dnineAC} & \n{dscoredAC} & --\\\bottomrule\end{tabular}
\end{table}
\section{Predictability ceiling}\label{sec:ceiling}
\begin{figure}[htbp]\centering\includegraphics[width=0.55\textwidth]{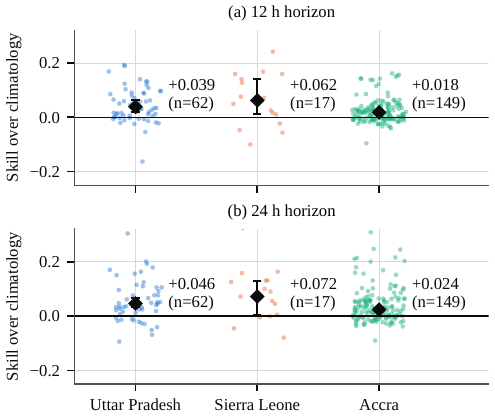}\caption{Skill of $Q_1$ over per-site climatology at irregular sites: one dot per site, diamond and bar are the median with 95\% site-bootstrap interval. (a) 12\,h horizon. (b) 24\,h horizon.}\label{fig:ceiling}\end{figure}

Table~\ref{tab:ceil} and Fig.~\ref{fig:ceiling} give the skill of $Q_0$ and $Q_1$. The Accra rows use a 300-site subset.
\begin{table}[htbp]\centering\footnotesize\setlength{\tabcolsep}{4pt}\caption{Median skill over per-site climatology (UP: Uttar Pradesh, SL: Sierra Leone; irr.: irregular, reg.: regular sites; scored sites in brackets). Intervals are in the released result tables.}\label{tab:ceil}
\begin{tabular}{llrrr}\toprule
Source & Sites & $Q_0$ & $Q_1$ & $Q_1{-}Q_0$\\\midrule
\multicolumn{5}{l}{\textit{12\,h horizon}}\\
UP & irr. (62) & $-$0.002 & +0.039 & +0.042\\
UP & reg. (62) & +0.019 & +0.160 & +0.128\\
SL & irr. (17) & $-$0.007 & +0.062 & +0.075\\
SL & reg. (17) & $-$0.009 & +0.051 & +0.041\\
Accra & irr. (149) & +0.000 & +0.018 & +0.015\\
Accra & reg. (143) & +0.000 & +0.032 & +0.030\\
\midrule
\multicolumn{5}{l}{\textit{24\,h horizon}}\\
UP & irr. (62) & $-$0.003 & +0.046 & +0.055\\
UP & reg. (62) & +0.009 & +0.156 & +0.147\\
SL & irr. (17) & +0.000 & +0.072 & +0.073\\
SL & reg. (17) & $-$0.008 & +0.057 & +0.049\\
Accra & irr. (149) & +0.001 & +0.024 & +0.023\\
Accra & reg. (143) & +0.004 & +0.059 & +0.048\\
\bottomrule\end{tabular}
\end{table}
\paragraph{The calendar alone is not enough at irregular sites.} At irregular Uttar Pradesh sites $Q_0$ has skill $\n{ceilQzeroUP12}$ at 12\,h and $\n{ceilQzeroUP24}$ at 24\,h; both intervals include zero. At regular sites it is small but positive ($\n{ceilQzeroregUP24}$ at 24\,h).
\paragraph{Recent outages add a measurable gain.} Replacing $Q_0$ by $Q_1$ gives $\Delta_{Q_1,Q_0}=\n{ceilgainUP12}$ (12\,h) and $\n{ceilgainUP24}$ (24\,h) at irregular Uttar Pradesh sites. Sierra Leone shows $\n{ceilgainSL12}$ and $\n{ceilgainSL24}$ with wider intervals ($\n{ceilnSL12}$ sites). A rule recorded before the runs (gain of at least 0.01, interval above zero, two of three sources) is met in all three (Accra $\n{ceilgainAC24}$ at 24\,h). At regular sites the gain is larger ($\n{ceilgainregUP24}$), as expected: recent history pins down the daily schedule.
\paragraph{Distance to an entropy limit.} Following Song et al.~\cite{song2010} we cut each record into 6\,h blocks, mark a block down if any bin is down, estimate the entropy rate~\cite{kontoyiannis1998} and get the best possible accuracy $\Pi^{\max}$ of next-block prediction from Fano's inequality. We compare it with four simple lookup tables (majority, time-of-day slot, persistence, slot plus previous block), taking the best per site, which is optimistic. The median gap $\Pi^{\max}$ minus best table is $\n{epsUP}$ at irregular Uttar Pradesh sites, $\n{epsSL}$ in Sierra Leone and $\n{epsAC}$ in Accra ($\n{epsregUP}$, $\n{epsregSL}$, $\n{epsregAC}$ at regular sites). This concerns a binary block event and simple tables, not the quantile models, so we draw no conclusion on how much room those models leave.
\paragraph{Reserve readout.} At the 90th percentile (a sizing quantity) skill at irregular Uttar Pradesh sites is $\n{resqninetyUP24}$ at 24\,h ($\n{resnUP24}$ sites). Sierra Leone intervals include zero ($\n{resqninetySL24}$), so we make no claim there.
\section{Neighbours at established sites}\label{sec:fleet}
\begin{figure}[htbp]\centering\includegraphics[width=0.55\textwidth]{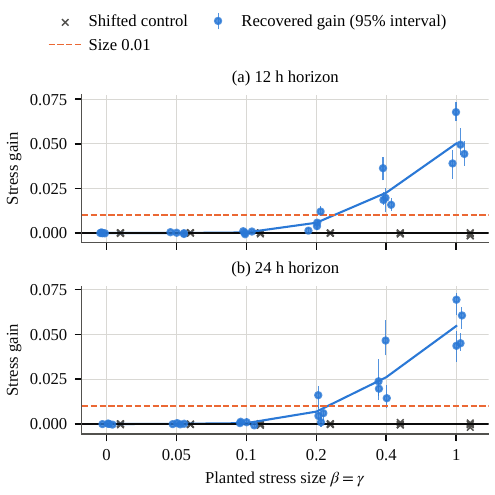}\caption{Recovered stress gain over own history against planted stress size on synthetic fleets (4 seeds per size); shifted-series control stays near zero. (a) 12\,h horizon. (b) 24\,h horizon.}\label{fig:detect}\end{figure}

\paragraph{Same-window neighbour values.} Adding the recent down share of the five nearest neighbours to $Q_1$ changes the Brier skill of predicting an outage onset within 6\,h by $\n{eelevenUP}$ in Uttar Pradesh (above zero, far below 0.01), $\n{eelevenSL}$ in Sierra Leone (0.01 not excluded) and $\n{eelevenAC}$ in Accra (slightly negative). A hidden-schedule model, which adds the same window one to seven days and two to four weeks earlier, gains $\n{eftQUP24}$ (Uttar Pradesh, 24\,h) and $\n{eftQAC24}$ (Accra), and $\n{eftQSL12}$ in Sierra Leone at 12\,h, a possible effect we do not claim.
\paragraph{Learned graph, distance graph, random graph.} A learned graph $G$ links each site to the five sites whose outage pattern (after removing each site's own time-of-day pattern) correlates most, estimated only on data before the earliest test cut-off. We compare $G$ with a distance graph $D$ (five nearest sites) and a random graph $R$. At irregular Uttar Pradesh sites the three gains over $Q_1$ are $\n{eftGUP24}$, $\n{eftDUP24}$ and $\n{eftRUP24}$ at 24\,h, indistinguishable. Before reading this as ``no graph information'' we need a positive control. The same code on a synthetic fleet with planted shared stress recovers $G{-}D=\n{ctlGDplanted24m}$ (24\,h), and the null fleet gives $\n{ctlGDnull24m}$. So the test sees a planted effect of this size.
\paragraph{Stress exposure and recovery.} A model with a site-level stress series and a recovery term gains $\n{edtnUP12}$ (12\,h) and $\n{edtnUP24}$ (24\,h) over own history in Uttar Pradesh, $\n{edtnAC12}$ and $\n{edtnAC24}$ in Accra, and about zero in Sierra Leone ($\n{edtnSL24}$), against about zero for the same model fed a time-shifted series (Uttar Pradesh, 24\,h: $\n{edtnctrlUP24}$). Fig.~\ref{fig:detect} shows what the harness recovers on synthetic fleets with planted stress size $\beta{=}\gamma$. The detection rule (site interval above zero while the shifted-series control includes zero) gives false positives in $\n{det0p024rate}$ fleets at size 0, $\n{det0p0524rate}$ at size 0.05 and $\n{det0p124rate}$ at 0.1 (24\,h), and detection in $\n{det0p224rate}$, $\n{det0p424rate}$ and $\n{det1p024rate}$ fleets at sizes 0.2, 0.4 and 1.0, with mean gains $\n{det0p224gain}$, $\n{det0p424gain}$ and $\n{det1p024gain}$. By a size rule (gain of at least 0.01) $\n{det0p424rateb}$ fleets pass at 0.4 and 1.0 and $\n{det0p224rateb}$ at 0.2, while the interval rule never exceeds $\n{det1p024rate}$ at any size, so the harness is noisy at every size. Three of the four real gains in Uttar Pradesh and Accra have intervals above zero (Uttar Pradesh 24\,h includes zero) and a control near zero, but all are below 0.01. We do not claim they are stress recovery.
\section{Cold start and the evaluation trap}\label{sec:cold}
\begin{figure}[htbp]\centering\includegraphics[width=0.55\textwidth]{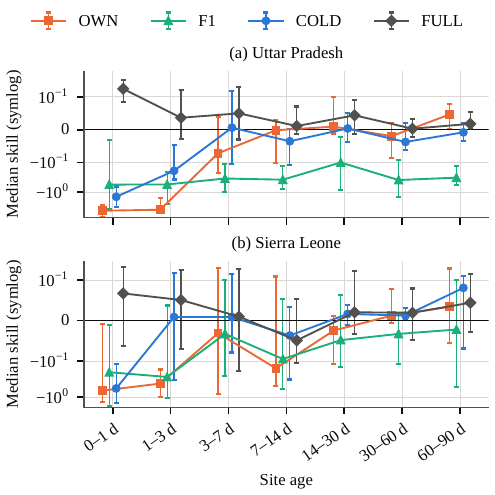}\caption{Skill against age since site birth at irregular sites, 24\,h, median with 95\% site-bootstrap interval (symmetric-log axis). OWN starts far below climatology; COLD is near it from about day three. (a) Uttar Pradesh. (b) Sierra Leone.}\label{fig:cold}\end{figure}

\paragraph{Protocol.} Sites are split into four folds by site. A held-out site is treated as born at its own test cut-off, and its history is the days since birth. Models trained on the other sites are scored on the held-out site by age bucket (0--1, 1--3, 3--7, 7--14, 14--30, 30--60, 60--90 days; 1--14 days pooled is the headline). The models are: \textbf{OWN}, the site's own past outcomes only (quantiles by 4-hour band when at least 15 samples exist, otherwise all hours, otherwise fleet-wide quantiles, frozen at the start of each age bucket; a weak baseline that does not learn); \textbf{F0}, a fleet calendar model with no site information; \textbf{F1}, F0 plus the level of the five nearest neighbours; \textbf{COLD}, F1 plus the site's own history since birth and age features, trained on synthetic births of the training sites; \textbf{COLDS}, COLD with the neighbour columns (level and distance) permuted over all held-out rows, so it tests real neighbour values against arbitrary ones; and \textbf{FULL}, a pooled model that sees the site's full history, as a reference. The matched control for the neighbour effect is COLDS, not F0: F0 knows nothing about the site and is far below OWN. Contrasts are computed at irregular held-out sites, with skill measured against the site's own climatology from its full training history.
\paragraph{Decision rules.} The rules were recorded in the project log (a private log, not a public registration). P1 and P2 were written first. Synthetic validation then showed that P1 passes under a null, so before any real run the research claim was moved to P3, and P1 kept as a product claim. We report all three; none was changed after real results were seen.
\begin{table}[htbp]\centering\footnotesize\caption{Decision rules for ages 1--14 days and outcome on real data.}\label{tab:rules}
\setlength{\tabcolsep}{3pt}\begin{tabular}{p{0.13\columnwidth}>{\raggedright\arraybackslash}p{0.46\columnwidth}>{\raggedright\arraybackslash}p{0.33\columnwidth}}\toprule
Rule & Condition & Outcome\\\midrule
P1 & COLD$-$OWN $\geq$0.02, interval above 0, at 12 or 24\,h, for both Uttar Pradesh and Sierra Leone & Not met: Sierra Leone $\n{coldprodSL12m}$ (12\,h), $\n{coldprodSL24m}$ (24\,h), intervals include zero\\
P2 & COLD within 0.02 of FULL & Not met: COLD$-$FULL $\n{coldgapfullUP12m}$ (12\,h), $\n{coldgapfullUP24m}$ (24\,h) in Uttar Pradesh\\
P3 & COLD$-$COLDS $\geq$0.01, interval above 0, same horizon, both sources & Not met: 24\,h Sierra Leone $\n{coldnbrSL24m}$ with lower bound $\n{coldnbrSL24lo}$; 12\,h Uttar Pradesh $\n{coldnbrUP12m}$\\
Recency & $Q_1{-}Q_0\geq0.01$, interval above 0, two of three sources (irregular sites) & Met (Sec.~\ref{sec:ceiling})\\\bottomrule\end{tabular}\end{table}
\paragraph{Real fleets.} In Uttar Pradesh COLD beats OWN at ages 1--14 days by $\n{coldprodUP12m}$ (12\,h) and $\n{coldprodUP24m}$ (24\,h), with intervals above zero. In Sierra Leone the gain is $\n{coldprodSL12m}$ and $\n{coldprodSL24m}$, with intervals including zero, so even the product claim holds for one fleet only (Tables~\ref{tab:rules}, \ref{tab:real}). COLD$-$FULL is $\n{coldgapfullUP24m}$ at 24\,h in Uttar Pradesh, and in the 14--30 day bucket it is below OWN ($\n{coldlateUP24}$). Adding neighbour level to the calendar-only fleet model (F1$-$F0) gives $\n{coldfoneUP24}$ at 24\,h in Uttar Pradesh, but without a shuffled version this is not evidence about neighbours either.
\paragraph{Where the gain sits.} Table~\ref{tab:age} and Fig.~\ref{fig:cold} split the contrasts by age. The large COLD$-$OWN gain exists only in the first three days. A frozen own-history table with a day or two of data is far below climatology (skill $\n{curveOWNa}$ on day one and $\n{curveOWNb}$ on days 1--3, Uttar Pradesh, 24\,h). COLD is at $\n{curveCOLDa}$ and $\n{curveCOLDb}$, still below climatology (F1 has a higher median on day one, $\n{curveF1am}$). From day three the two medians are close (Table~\ref{tab:age}). FULL is at $\n{curveFULLcm}$ (days 3--7) and $\n{curveFULLdm}$ (days 7--14). So the practical statement is narrow: a fleet-trained model is much less bad than a frozen own-history table in the first days, and after about a week the site's own history is as good. The neighbour contrast COLD$-$COLDS stays above zero up to 60 days in both fleets, long after own history has accumulated, which suggests an artefact of the permutation control; we do not read it as neighbour information.

\begin{figure}[htbp]\centering\includegraphics[width=0.55\textwidth]{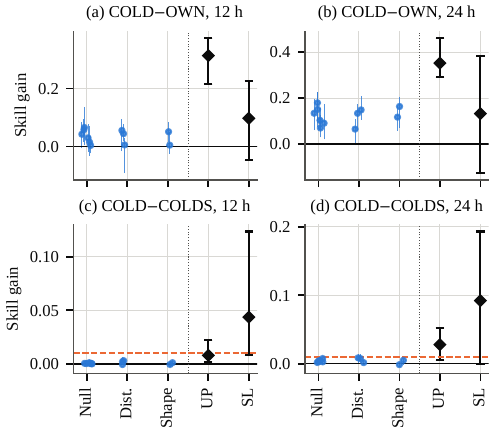}\caption{(a), (b) Gain over the naive own-history model (COLD$-$OWN). (c), (d) Gain over the shuffled-neighbour control (COLD$-$COLDS). Synthetic fleets with a planted null, district or shape effect (one dot each) and real fleets UP and SL (with interval); dashed line is the 0.01 rule.}\label{fig:trap}\end{figure}

\begin{table}[htbp]\centering\footnotesize\setlength{\tabcolsep}{4pt}\caption{Real fleets, medians by age of the site (UP: Uttar Pradesh, SL: Sierra Leone; 12 and 24\,h). The neighbour contrast COLD$-$COLDS stays above zero to 60 days in both fleets, long after own history has accumulated, which suggests an artefact of the permutation control; we do not read it as neighbour information.}\label{tab:age}
\begin{tabular}{lrrrr|rrrr}\toprule
 & \multicolumn{4}{c|}{COLD$-$OWN} & \multicolumn{4}{c}{COLD$-$COLDS}\\
Age & UP 12 & UP 24 & SL 12 & SL 24 & UP 12 & UP 24 & SL 12 & SL 24\\\midrule
0-1 d & +2.75 & +3.33 & $-$0.02 & $-$0.05 & +0.060 & +0.423 & +0.210 & +0.299\\
1-3 d & +2.72 & +3.82 & +0.21 & +0.18 & +0.034 & +0.057 & +0.028 & +0.055\\
3-7 d & +0.01 & +0.06 & +0.07 & +0.15 & +0.011 & +0.035 & +0.020 & +0.096\\
7-14 d & $-$0.02 & $-$0.01 & $-$0.04 & $-$0.01 & +0.006 & +0.019 & +0.057 & +0.082\\
14-30 d & $-$0.01 & $-$0.03 & +0.06 & +0.06 & +0.007 & +0.016 & +0.035 & +0.077\\
30-60 d & +0.02 & +0.03 & +0.03 & +0.02 & +0.006 & +0.015 & +0.018 & +0.045\\
60-90 d & $-$0.02 & $-$0.03 & $-$0.02 & $-$0.01 & +0.004 & +0.007 & +0.001 & $-$0.001\\
\bottomrule\end{tabular}\end{table}
\begin{table}[htbp]\centering\footnotesize\setlength{\tabcolsep}{4pt}\caption{Real fleets, ages 1--14 days: gain contrasts in skill, median over held-out sites with 95\% site-bootstrap interval.}\label{tab:real}
\begin{tabular}{lllrr}\toprule
Source & Horizon & Contrast & Median [95\% interval] & Sites\\\midrule
Uttar Pradesh & 12 h & COLD$-$OWN & +0.313 [+0.214, +0.373] & 52\\
Uttar Pradesh & 12 h & COLD$-$COLDS & +0.008 [+0.002, +0.022] & 52\\
Uttar Pradesh & 12 h & COLD$-$FULL & $-$0.038 [$-$0.090, $-$0.019] & 52\\
Uttar Pradesh & 12 h & F0$-$OWN & $-$0.762 [$-$1.298, $-$0.460] & 52\\
Uttar Pradesh & 24 h & COLD$-$OWN & +0.352 [+0.290, +0.462] & 52\\
Uttar Pradesh & 24 h & COLD$-$COLDS & +0.028 [+0.005, +0.052] & 52\\
Uttar Pradesh & 24 h & COLD$-$FULL & $-$0.049 [$-$0.102, $-$0.014] & 52\\
Uttar Pradesh & 24 h & F0$-$OWN & $-$0.921 [$-$1.841, $-$0.659] & 52\\
Sierra Leone & 12 h & COLD$-$OWN & +0.097 [$-$0.048, +0.226] & 14\\
Sierra Leone & 12 h & COLD$-$COLDS & +0.044 [+0.008, +0.124] & 14\\
Sierra Leone & 12 h & COLD$-$FULL & $-$0.038 [$-$0.083, +0.023] & 14\\
Sierra Leone & 12 h & F0$-$OWN & $-$0.136 [$-$0.360, +0.214] & 14\\
Sierra Leone & 24 h & COLD$-$OWN & +0.132 [$-$0.127, +0.382] & 14\\
Sierra Leone & 24 h & COLD$-$COLDS & +0.092 [$-$0.001, +0.193] & 14\\
Sierra Leone & 24 h & COLD$-$FULL & $-$0.015 [$-$0.091, +0.056] & 14\\
Sierra Leone & 24 h & F0$-$OWN & $-$0.109 [$-$0.501, +0.272] & 14\\
\bottomrule\end{tabular}\end{table}
\paragraph{The trap.} On synthetic fleets with no neighbour effect (six seeds; Table~\ref{tab:synth}, Fig.~\ref{fig:trap}), COLD$-$OWN at 24\,h has fleet mean $\n{synprodnull24mean}$ (range $\n{synprodnull24lo}$ to $\n{synprodnull24hi}$), with the interval above zero in $\n{synprodnull24pos}$ fleets; at 12\,h it is $\n{synprodnull12mean}$ ($\n{synprodnull12pos}$). The matched control gives $\n{synnbrnull24mean}$ (range $\n{synnbrnull24lo}$ to $\n{synnbrnull24hi}$) at 24\,h and $\n{synnbrnull12mean}$ at 12\,h. The cause is in the baseline and in what COLD sees. OWN is a frozen table that equals the fleet average on day one, while COLD has recency features that OWN lacks. The calendar-only fleet model F0 is \emph{below} OWN on null and real fleets (Uttar Pradesh $\n{coldfzeroUP24m}$ at 24\,h) and COLD is far above F0, so the gain comes from COLD's own-history features and not from fleet borrowing. COLD$-$OWN mostly reflects the collapse of OWN in the first three days plus the recency features of COLD (Sec.~\ref{sec:ceiling}). A fair baseline for a fleet-borrowing claim would be an own-history learned model without fleet inputs; we did not run it. So COLD$-$OWN cannot be read as evidence about neighbours; COLD$-$COLDS is better matched, though biased (null range $\n{synnbrnull24lo}$ to $\n{synnbrnull24hi}$). The real Uttar Pradesh gain of $\n{coldprodUP24m}$ is above the null range, and the real neighbour gain of $\n{coldnbrUP24m}$ is above $\n{synnbrnull24hi}$.
\begin{table}[htbp]\centering\footnotesize\setlength{\tabcolsep}{4pt}\caption{Synthetic fleets, ages 1--14 days: mean over fleets of the fleet-median contrast [min, max across fleets]. Planted effects give COLD$-$COLDS about the same as the null range.}\label{tab:synth}
\begin{tabular}{llrlll}\toprule
Synthetic fleets & Horizon & Fleets & COLD$-$OWN & COLD$-$COLDS & COLD$-$FULL\\\midrule
no planted effect & 12 h & 6 & +0.036 [+0.004, +0.065] & +0.000 [+0.000, +0.001] & $-$0.058 [$-$0.086, $-$0.017]\\
no planted effect & 24 h & 6 & +0.121 [+0.070, +0.179] & +0.004 [+0.002, +0.008] & $-$0.074 [$-$0.084, $-$0.060]\\
planted district rates & 12 h & 3 & +0.035 [+0.006, +0.055] & +0.001 [$-$0.001, +0.003] & $-$0.057 [$-$0.091, $-$0.035]\\
planted district rates & 24 h & 3 & +0.116 [+0.065, +0.148] & +0.006 [+0.002, +0.009] & $-$0.074 [$-$0.082, $-$0.066]\\
planted daily shapes & 12 h & 2 & +0.028 [+0.005, +0.051] & +0.000 [$-$0.001, +0.001] & $-$0.033 [$-$0.055, $-$0.010]\\
planted daily shapes & 24 h & 2 & +0.140 [+0.117, +0.163] & +0.002 [$-$0.001, +0.005] & $-$0.064 [$-$0.076, $-$0.053]\\
\bottomrule\end{tabular}\end{table}
\paragraph{Power of the neighbour test.} Synthetic fleets with planted shared district rates (three seeds) give COLD$-$COLDS of $\n{synnbrcov124mean}$ at 24\,h (range $\n{synnbrcov124lo}$ to $\n{synnbrcov124hi}$), close to the null range ($\n{synnbrnull24lo}$ to $\n{synnbrnull24hi}$), and on null fleets the interval excludes zero in $\n{synnbrnull24pos}$ fleets, so the control is not clean. The test detects planted effects of these sizes only weakly. Real neighbour gains at new sites, $\n{coldnbrUP24m}$ (Uttar Pradesh, 24\,h) and $\n{coldnbrSL12m}$ (Sierra Leone, 12\,h), have medians above every synthetic fleet median, but a median above the maximum of six null fleets is not a test. The Uttar Pradesh 12\,h gain ($\n{coldnbrUP12m}$) is below 0.01 and the Sierra Leone 24\,h interval includes zero. We therefore do not claim that neighbours help new sites. We say only that the real fleets differ from our synthetic ones in a way these controls do not explain.
\section{Synthetic fleets}\label{sec:synth}
Every real-data conclusion is tied to a synthetic check. The generator makes half-hourly availability for 120 sites over 540 days, half of them irregular. The outage hazard and repair probability per bin are
\begin{align}
h_{s,t}&=\min\{h_0\,\mathrm{prof}_s[\mathrm{slot}(t)]\,e^{\beta S_t}(1+\alpha\,r_{s,t}),\,0.9\},\\
\rho_{s,t}&=\min\{\rho_0\,e^{-\gamma S_t},\,0.9\},
\end{align}
where $\mathrm{prof}_s$ is a time-of-week profile (flat at irregular sites), $S_t$ a latent stress series, $r_{s,t}$ a recent-outage indicator, and $\beta,\gamma,\alpha$ the planted sizes. Flags plant shared district rates and shared daily shapes. With all sizes zero the fleet is a null fleet. We use it for null fleets (six seeds), planted fleets (three seeds for district rates, two for daily shapes, four seeds at each of six stress sizes), and positive controls for the graph test. It plants only what we thought of, so a null on it bounds our methods, not the data. We did not test shape sharing.
\section{What this means}
\paragraph{For a new site.} A fleet-trained model is much less bad than a frozen own-history table for the first three days in Uttar Pradesh, but on day one it is still below climatology, and the simpler F1 has a higher median. After about a week own history is as good. The evidence for Sierra Leone is not there. Whether neighbours matter is a separate question; its test (COLD$-$COLDS) is inconclusive.
\paragraph{Why the trap arises.} A baseline that fails for a trivial reason makes any alternative look good, the pattern the recommender literature warns of~\cite{schein2002}. A frozen table has no way to use recent outcomes, so any model with recency features beats it whether or not the fleet holds information about the site.
\paragraph{A checklist for cold-start claims.} Report (a) the gain over the naive baseline, (b) the gain over a matched control, (c) the range of both on null synthetic fleets, and (d) a positive control showing which planted effect the test can see. In our data (c) changes what (a) means, and (d) shows the neighbour test is weak.
\section{Claims and what supports them}
Table~\ref{tab:claims} lists each claim we considered, the evidence for it and our verdict.
\begin{table}[htbp]\centering\footnotesize\caption{Claims and verdicts. Intervals are in the result tables released with the code.}\label{tab:claims}
\begin{tabular}{p{0.03\textwidth}>{\raggedright\arraybackslash}p{0.4\textwidth}>{\raggedright\arraybackslash}p{0.35\textwidth}>{\raggedright\arraybackslash}p{0.12\textwidth}}\toprule
\# & Claim & Evidence & Verdict\\\midrule
1 & Calendar-only models do not beat climatology at irregular sites & $Q_0$ skill $\n{ceilQzeroUP24m}$ (Uttar Pradesh, 24\,h) & Kept\\
2 & Recent outages add skill at irregular sites & $\n{ceilgainUP24}$ (Uttar Pradesh, 24\,h); all three sources & Kept\\
3 & Simple tables on a 6\,h block event are within a few hundredths of an estimated entropy limit & gap $\n{epsUP}$ (Uttar Pradesh) & Softened\\
4 & Neighbours add under 0.01 at established sites & graph $\n{eftGUP24}$, distance $\n{eftDUP24}$, random $\n{eftRUP24}$; positive control $\n{ctlGDplanted24m}$ & Kept for Uttar Pradesh and Accra\\
5 & Stress-recovery gain at established sites is below 0.01 & $\n{edtnUP12}$ (Uttar Pradesh, 12\,h); harness sees $\geq$0.02 & Softened\\
6 & COLD$-$OWN is not evidence of neighbour information & null fleets $\n{synprodnull24mean}$ vs control $\n{synnbrnull24mean}$ & Kept\\
7 & A fleet-trained model beats a frozen own-history table at new sites & Uttar Pradesh $\n{coldprodUP24m}$ (1--14 d pooled, gain in the first three days); Sierra Leone includes zero & Softened\\
8 & Neighbours help new sites & real $\n{coldnbrUP24m}$; weak planted recovery; P3 missed & Not claimed\\
9 & The cold-start model matches full history by two weeks & gap $\n{coldgapfullUP24m}$ & Dropped\\
\bottomrule\end{tabular}\end{table}
\section{Limitations}
\paragraph{Data.} Three fleets are not a random sample of grids. A ``down'' bin is derived from voltage or a power monitor, so it can be a monitor fault, and Uttar Pradesh sites are observed only about a quarter of the time. Half-hour bins hide short cuts. Cold start was run on Uttar Pradesh and Sierra Leone only; the Accra recency test uses a 300-site subset ($\n{dscoredAC}$ scored).
\paragraph{Models.} We used small gradient-boosted trees and did not compare with pretrained time-series models or deep survival models, so a stronger model could raise the ceiling. The entropy limit depends on its estimator and on a binary block summary. We scored statistical loss, not dispatch cost.
\paragraph{Controls.} Synthetic fleets plant only the effects we thought of, and at sizes that proved too weak for the neighbour test. The null range rests on six fleets and the planted ranges on two or three. The shuffled-neighbour control is not clean, OWN is a weak baseline, and we did not run an own-history learned model without fleet inputs.
\paragraph{Statistics.} All cold-start results use one assignment of sites to folds. Intervals are by site and ignore dependence between neighbouring sites. We report many contrasts (two horizons, two sources, seven age buckets, a ``12 or 24\,h'' rule) with no correction for multiple looks.
\section{Future work}
(1) Add the missing baseline: an own-history learned model without fleet inputs, so that fleet borrowing is measured against a fair comparison. (2) Make the neighbour test stronger, with more null and planted fleets, more fold assignments, and a control that permutes only the neighbour values, and run cold start on Accra. (3) Add weather and grid-operator signals, and compare with pretrained time-series models~\cite{ansari2025,shchur2025}, which may close part of the gap to the entropy limit. (4) Score decisions as well as loss, for example reserve cost for a battery. (5) Test on more fleets and on a final held-out window.
\section{Conclusion}
At irregular sites the calendar alone gives no gain over each site's time-of-week quantiles, and recent outages give a measurable one. In Uttar Pradesh and Accra neighbours add under 0.01 at sites with history, and a planted graph effect of $\n{ctlGDplanted24m}$ is recovered. For new sites the common comparison with a naive own-history table is misleading: it shows a gain of $\n{synprodnull24mean}$ at 24\,h on synthetic fleets where neighbours carry no information. A neighbour claim needs a matched shuffled-neighbour control, the null range of both contrasts, and a positive control. On real fleets the neighbour gain at new sites is above every synthetic median, but the controls are weak and all three cold-start decision rules were missed, so we do not claim it. The firm result is a method for judging such claims, with its misses reported.
\section*{Data and code availability}
\small Data: nLine GridWatch (Accra and Sierra Leone), \url{https://nline.io/public-data/gridwatch}, CC BY-NC 4.0; ESMI minute-wise voltage data (Uttar Pradesh)~\cite{esmi2019}, \url{https://doi.org/10.7910/DVN/CLLZZM}, CC0. Code, synthetic generator, figure scripts and result tables: \url{https://github.com/incognitogk9/gridfail}.
\section*{Acknowledgment}
The author discloses that large language models were used to assist with drafting, revising and copy-editing the text and with developing and reviewing the analysis code, under the author's direction. The author reviewed and verified all AI-assisted content against the experimental data and takes full responsibility for the content of this paper.

\end{document}